\documentclass[a4paper,twoside]{article}

\usepackage{epsfig}
\usepackage{subcaption}
\usepackage{calc}
\usepackage{amssymb}
\usepackage{amstext}
\usepackage{amsmath}
\usepackage{amsthm}
\usepackage{multicol}
\usepackage{pslatex}
\usepackage{apalike}
\IfFileExists{algorithm2e.sty}{%
  \usepackage[linesnumbered,ruled,vlined]{algorithm2e}%
}{%
  \providecommand{\SetAlCapHSkip}[1]{}%
  \providecommand{\SetAlCapNameFnt}[1]{}%
}
\usepackage[bottom]{footmisc}
\usepackage{booktabs}

\usepackage[protrusion=true,expansion=true]{microtype}

\usepackage{array}
\usepackage{url}
\usepackage{xcolor}
\usepackage{flushend}
\usepackage[hidelinks,hyperfootnotes=false]{hyperref}
\usepackage{SCITEPRESS}
\AddToHook{para/begin}{%
  \ifdim\baselineskip=11.5pt\relax
    \baselineskip=11.5pt plus .25pt\relax
  \fi}

\newcommand{\tableformat}{%
  \centering\footnotesize
  \setlength{\tabcolsep}{3pt}%
  \renewcommand{\arraystretch}{1.24}%
  \setlength{\heavyrulewidth}{.8pt}%
  \setlength{\lightrulewidth}{.4pt}%
  \setlength{\aboverulesep}{2.6pt}%
  \setlength{\belowrulesep}{2.6pt}%
}
\newcolumntype{L}[1]{>{\raggedright\arraybackslash}p{#1}}
\newcommand{\thd}[1]{\textbf{#1}}
\begin{document}

\title{Hidden Transform Reuse as a Risk Factor for Multi-Exposure Face Template Linkage}

\author{
\authorname{Luigi Colluto\thanks{Luigi Colluto and Manish Raj Moriche contributed equally. 
\emph{\textsuperscript{*}Corresponding author}}, 
Manish Raj Moriche\footnotemark[1] and Sani M. Abdullahi\textsuperscript{*}}
\affiliation{Maersk Mc-Kinney Moller Institute, Center for Industrial Software, University of Southern Denmark}
\email{lucol24@student.sdu.dk, maraj24@student.sdu.dk, saa@mmmi.sdu.dk}
}


\abstract{Cancelable face templates are typically evaluated one record at a time, but in practice, an attacker may gain access to multiple protected records belonging to the same person. This study investigates whether the reuse of hidden transforms across multiple records increases linkage risk when attackers are trained on paired examples drawn from the same transform pool, using identity-disjoint training and testing. We evaluate IoM-GRP and PolyProtect on the MOBIO and SCface datasets under a fixed evaluation setup, considering one to ten exposures across three key scenarios: fresh keys, a shared key, and recurring transform pools. Across 672 trained endpoints, all eight prespecified pool-of-four comparisons show significant increases in linkage performance as the number of exposures grows, whereas all 56 fresh-key endpoints remain consistent with chance-level performance. Additional experiments using independently generated transform pools on MOBIO and FEI, together with exploratory BioHash experiments on MOBIO, FEI, LFW, and SCface, further demonstrate that the effect varies across datasets and protection mechanisms. Notably, increasing the transform pool size does not consistently reduce linkage risk. Finally, we introduce a key-scope reuse bound as a data-free indicator that can help identify potential implementation weaknesses during security audits. The utility of fresh-key configurations and the extent of linkage risk in real-world deployments remain open questions.}

\onecolumn \maketitle \setcounter{footnote}{0} \normalsize \vfill

\section{\uppercase{Introduction}}
\noindent Biometric template protection aims to reduce the risks associated with compromised templates while preserving recognition accuracy. In practice, however, a system may store multiple protected records linked to the same account, making it important to consider how these records could be analyzed together rather than evaluating each template in isolation. Previous studies have explored the risks associated with multiple records, cross-matching, and information leakage from the combination of protected templates \cite{li2014multiplicity,polyprotect2022,maximal2024,benchmark2025}. Building on these works, we focus on a more specific question: under which key-reuse conditions can a learned attacker improve same-person linkage by accessing additional protected face records?

We evaluate an attacker trained on paired source and protected face records generated using the same hidden transform pool as the target records while ensuring that the training and test sets contain different identities. This setup gives the attacker access to samples that reflect the transforms used on the target records, allowing it to learn patterns associated with the recurring pool. Training on records protected with unrelated keys would represent a different threat model. Our objective is to determine whether
the attacker can link protected records to identities in a known gallery of unprotected faces. However, investigating how common this key-reuse practice is in real-world deployments is left for future work.

Our main findings come from a prespecified follow-up study using the MOBIO (Mobile Biometrics) and SCface (Surveillance Camera Face) datasets to evaluate IoM-GRP (Index-of-Max hashing with Gaussian random projections) and PolyProtect (Polynomial face-embedding protection) across four record counts and four key conditions: fresh keys, a shared key, and recurring pools of four and eight transforms. The primary analysis comprises eight predefined comparisons between one and ten protected records under the pool-of-four condition. Earlier experiments on MOBIO, LFW (Labeled Faces in the Wild), SCface and FEI (FEI University) databases are reported separately as supporting evidence and are not combined with the primary analysis. Our main contributions are as follows:
\begin{itemize}
  \item A controlled comparison of fresh keys and reused hidden transform pools for linking multiple face records, with identity-separated training and attackers given access to the same pool.
  \item A multi-seed evaluation across two identity assignments, two datasets, and two protection methods, with eight prespecified pool-4 contrasts and Holm-adjusted tests.
  \item Additional experiments with independently generated pools on MOBIO and FEI and a BioHash pool-size analysis on MOBIO that show sensitivity to pool draw and partition.
  \item Evidence that larger pools do not always lead to less identity leakage, along with a simple bound on key reuse that translates the attack findings into a practical implementation audit check.
\end{itemize}
\section{\uppercase{Related Work}}
\subsection{Cancelable Biometrics and Protection Requirements}
Cancelable biometrics aim to limit the consequences of template compromise by applying intentional, key-dependent transformations that can be renewed after revocation \cite{ratha2001enhancing,patel2015cancelable}. The International Organization for Standardization and the International Electrotechnical Commission (ISO/IEC) 24745 standard identifies irreversibility, unlinkability, and renewability as central protection requirements \cite{iso24745}. 

A recent survey by Abdullahi et al. distinguishes attacks by the information available about templates, keys, scores, and decision functions \cite{abdullahi2024survey}. This distinction motivates an explicit knowledge boundary in our threat model: the attacker sees paired source and protected training examples from the target transform pool, but receives neither the transform parameters nor pool-slot labels. 

Existing schemes use different transformation mechanisms, including random-projection BioHashing \cite{teoh2004biohashing}, IoM-GRP \cite{jin2018iom}, randomized multilayer perceptron hashing (MLP-Hash) \cite{mlphash2023}, and PolyProtect \cite{polyprotect2022}.

\subsection{Linkability, Multiple Records, and Learned Attacks}
Unlinkability evaluation traditionally compares scores from mated and non-mated protected-template pairs \cite{gomezbarrero2018unlinkability}. More recent benchmarks additionally measure recognition performance and information-theoretic leakage from protected embeddings \cite{benchmark2025}. These evaluations characterize particular templates or pairs, whereas our question is whether a learned attacker can exploit a \emph{set} of protected records from one person to improve identity linkage.

Record-multiplicity attacks establish that several protected templates can reveal information unavailable from one template. Li and Hu demonstrated attacks on transformed fingerprint templates when transformation parameters were disclosed \cite{li2014multiplicity}. PolyProtect experiments examined inversion from as many as ten protected versions of an embedding under known parameters and reported linkage across images \cite{polyprotect2022}. A maximal-leakage analysis considered combinations of protected biometric templates, including different-key settings \cite{maximal2024}. These results motivate multi-record evaluation, but do not by themselves isolate the effect of repeatedly drawing from a small, \emph{hidden} transform pool in our paired-training setting.

Learned attacks can also recover signals missed by native protected-template similarity scores. Prior work reconstructed face information from protected representations with knowledge of the protection method \cite{otroshi2024breaking}, while distillation-based attacks recovered identity information from privacy-preserving face representations despite unknown per-query randomness \cite{facelinkgen2026}. These studies motivate learned linkage attacks, but do not isolate the combination of multiple records and reuse of a small hidden transform pool tested here.

To distinguish our work from these approaches, Table~\ref{tab:related} compares the threat assumptions and measurements used in previous studies. We vary the number of protected images and whether the underlying transforms are fresh, shared, or sampled from a recurring pool. The attacker learns from paired source and protected records but receives neither the secret transform values nor pool-slot labels, as training and test identities are separate.
\begin{table*}[t]
\caption{\textbf{Threat models in prior work.} The eight studies listed do not report the fresh-key versus hidden-pool comparison we test. We use fresh keys, a shared key and pools of four or eight transforms (two to ten in supporting tests).}
\label{tab:related}
\tableformat
\renewcommand{\arraystretch}{1.08}
\setlength{\tabcolsep}{4pt}
\begin{tabular*}{\linewidth}{@{\extracolsep{\fill}}L{.177\linewidth}L{.221\linewidth}L{.145\linewidth}L{.188\linewidth}L{.194\linewidth}@{}}
\toprule
\thd{Study} & \thd{Data and protection} & \thd{Records} & \thd{Attacker knowledge} & \thd{Attack or measure} \\
\midrule
\cite{li2014multiplicity} & Fingerprints, four cancelable schemes & Multiple & Disclosed parameters & Cryptanalytic recovery \\
\addlinespace[4pt]
\cite{gomezbarrero2018unlinkability} & Generic template protection & Pairs & Depends on scheme & Score-based unlinkability \\
\addlinespace[4pt]
\cite{polyprotect2022} & Faces, PolyProtect & 1--10 versions of a single vector & Parameters disclosed for inversion & Inversion and pairwise linkage \\
\addlinespace[4pt]
\cite{maximal2024} & Face and voice, BioHash, MLP-Hash, IoM-GRP, HE & Multiple, including different keys & Depends on scenario & Joint-score maximal leakage \\
\addlinespace[4pt]
\cite{benchmark2025} & Faces and other modalities, six or more schemes & One & Sample-specific and stolen keys & EER, unlinkability and mutual information \\
\addlinespace[4pt]
\cite{otroshi2024breaking} & Faces, BioHash, MLP-Hash, HE & One & Known protection scheme & Face reconstruction \\
\addlinespace[4pt]
\cite{facelinkgen2026} & Faces, seven privacy-preserving systems & One query & Unknown per-query randomness & Linkage by distillation \\
\addlinespace[4pt]
\cite{han2026} & Face embeddings, diffusion model & One embedding & Leaked embedding and black-box model & Face reconstruction \\
\midrule
\thd{This study} & Faces, IoM-GRP and PolyProtect (also BioHash and MLP-Hash) & 1, 2, 5 or 10 distinct images & Same-pool pairs, hidden keys and slot labels & Closed-set top-1 linkage from a set of records \\
\bottomrule
\end{tabular*}
\par\vspace{2pt}
\raggedright\emph{HE} = homomorphic encryption.\quad \emph{EER} = equal error rate.
\end{table*}

Moreover, Han et al.\ use a Kolmogorov--Arnold network to map a face embedding into a representation that conditions an identity-preserving diffusion model \cite{han2026}. They assess whether a reconstructed face can impersonate the subject. Our attacker instead ranks gallery identities using an embedding predicted from multiple protected records.

Guo et al.\ introduce FaceLinkGen, which learns to map protected inputs to embeddings produced by a fixed ArcFace model \cite{facelinkgen2026}. They evaluate image-based privacy-preserving face recognition (PPFR) and face de-identification (De-ID) with a large gallery. The De-ID setting uses cross-image identity supervision and a clean-domain preservation loss. We adapt the single-input PPFR cosine-distillation objective to protected vectors from MOBIO and SCface (Section~\ref{sec:facelinkgen-adaptation}). To isolate the effect of the training objective, we keep the architectures, identities, galleries and probe sets fixed across both methods. The adapted baseline minimizes cosine loss alone. Our attacker adds a mean squared error term. Both methods predict a normalized embedding in the original ArcFace space without reconstructing a face image. Section~\ref{sec:sensitivity} also compares the learned attacker with a training-free reference that uses a protected gallery with the same identities and probe sets.

\section{\uppercase{Threat Model}}
Consider an attacker who wants to link protected face templates to a person's identity. The attacker receives $n\in\{1,2,5,10\}$ protected templates made from different images of the same test subject. The attacker also has paired original and protected embeddings for other individuals and uses these pairs to learn a mapping toward the original embedding space. Training, validation, and test identities do not overlap.

The key distinction is how the protection transforms are assigned. Under \emph{fresh keys}, each record uses an independently sampled transform. Under a \emph{shared key}, every record uses the same transform. Under a \emph{recurring pool}, a record uses a transform drawn from a hidden pool of four or eight. For recurring pools, the attacker's paired training data and the target records use the same realized pool. The attacker sees the protected outputs but not the secret transform parameters, key values, or pool-slot labels. Paired training on the same pool is a strong assumption that may not hold for an external attacker.

\begin{figure*}[t]
\centering
\includegraphics[width=\linewidth]{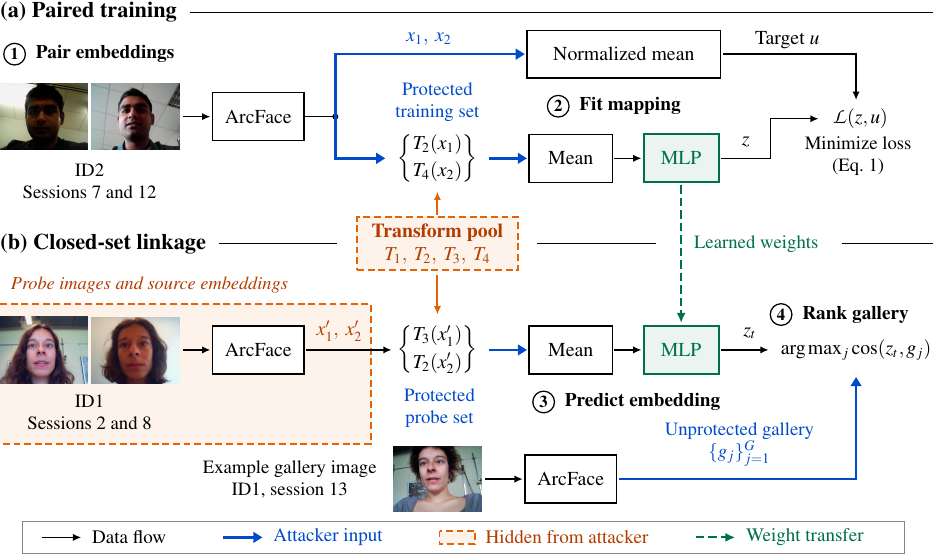}
\caption{\textbf{Training and closed-set linkage with a hidden pool of four transforms.} In steps 1--2, the mean-MLP learns to predict the normalized mean $u$ of ID2's two ArcFace embeddings from their protected counterparts. In steps 3--4, the attacker maps ID1's protected probes to $z_t$ and ranks gallery identities by cosine similarity to $z_t$. The MOBIO example \cite{mobio} illustrates reuse of $T_2$ across identities. The transform assignments are schematic.}
\label{fig:threat}
\end{figure*}

{\widowpenalty=10000\relax\looseness=-1\relax At test time, the attacker compares the predicted embedding with an unprotected gallery containing one template of each candidate identity. The true identity is guaranteed to be in this small gallery. Thus, success means \emph{closed-set top-1 linkage}, not reconstruction or identification in an open-world search. We assume the attacker already knows which protected records belong to one target, and do not model compromised key services, internet-scale galleries, or access limited to accept/reject decisions. Figure~\ref{fig:threat} summarizes what the attacker sees and how linkage is measured. Fresh-key experiments provide a control for reuse, but deployment feasibility is not established here, as verification across records protected with independent transforms would require a securely managed matching procedure.\par}

\section{\uppercase{Methods}}
\subsection{Datasets and Experimental Protocol}
The primary evaluation uses the MOBIO \cite{mobio,mobioPortal} and SCface \cite{scface,scfacePortal} datasets. MOBIO was collected at six sites in five countries using a mobile phone and a laptop. Our protocol selects one still image from each of 12 sessions for each of 150 identities. SCface uses one visible mugshot gallery image and 21 surveillance images per identity across seven modes and three distances: 15 visible images from cam1--5 and six infrared night-vision images from cam6--7. The separate infrared mugshot (cam8) and nine controlled-pose images are excluded. The dataset documentation describes uncontrolled indoor illumination, cameras positioned above subjects' heads, and subjects not looking at a fixed point. MOBIO was captured under varying pose and illumination, and faces can be partly visible \cite{mobioConditions}. 

Our experiment uses session labels for MOBIO and camera and distance labels for SCface. Pose and occlusion were not scored in our protocol. Supporting experiments also use FEI database, a controlled high-resolution pose/expression collection, with 200 identities \cite{fei2010}, and LFW, an unconstrained collection sampled here as 12 images for each of 125 identities \cite{lfw2007}. These dataset differences mean that results across them are contextual, not a controlled comparison of capture factors. The local inputs used for the reruns are 512-dimensional normalized ArcFace vectors \cite{deng2019arcface}. Extraction records identify YuNet and the InsightFace \texttt{buffalo\_l}/\texttt{w600k\_r50} checkpoint. MOBIO metadata carry the label \texttt{antelopev2}, but re-extracting 24 sampled local vectors with the recorded checkpoint reproduced them exactly. The frozen primary run lacks input hashes, so its exact input files and checkpoint cannot be independently verified. The SCface documentation illustrates these capture conditions \cite{scfacePortal,scfaceRelease}. Table~\ref{tab:datasets} gives the selected identities, successful embeddings, identity split sizes, and closed-set chance rates. No individual appears in more than one group within a split.

\begin{figure*}[t]
\centering
\includegraphics[width=\linewidth]{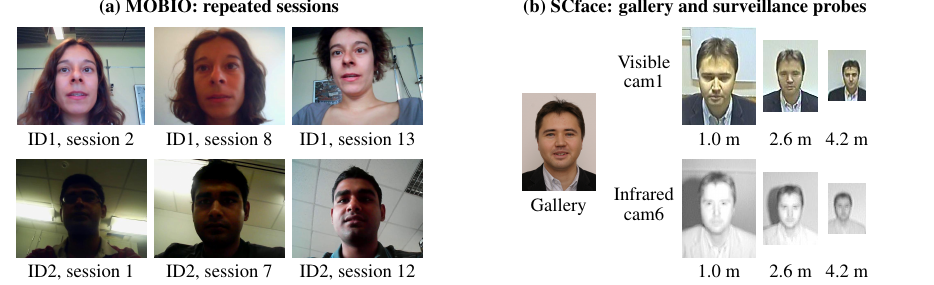}
\caption{\textbf{Capture conditions.} Examples from MOBIO and SCface \cite{mobio,scface}. ID1 and ID2 denote the same MOBIO subjects as in Figure~\ref{fig:threat}. Session labels are original. All SCface images show subject 001. Each probe column pairs visible and infrared views at the same distance from the same camera.}
\label{fig:dataset-examples}
\end{figure*}

Figure~\ref{fig:dataset-examples} illustrates the session and capture conditions in the two primary datasets. MOBIO yielded 1,799 embeddings from 1,800 selected images, and SCface yielded 2,851 from 2,860; failed detections were not replaced.

\begin{table}[t]
\caption{\textbf{Dataset composition.} The split gives training, validation and test identity counts. Chance is the probability of a correct random gallery match.}
\label{tab:datasets}
\tableformat
\setlength{\tabcolsep}{1pt}
\begin{tabular*}{\linewidth}{@{\extracolsep{\fill}}lrrrr@{}}
\toprule
\thd{Dataset} & \thd{IDs} & \thd{Split} & \thd{Embeddings} & \thd{Chance} \\
\midrule
MOBIO & 150 & 90/30/30 & 1{,}799 & 3.33\% \\
SCface & 130 & 78/26/26 & 2{,}851 & 3.85\% \\
\addlinespace[2pt]
FEI & 200 & 120/40/40 & 2{,}378 & 2.50\% \\
LFW & 125 & 75/25/25 & 1{,}500 & 4.00\% \\
\bottomrule
\end{tabular*}
\end{table}

For each dataset and protection method, we test one, two, five, or ten records per person. The records are drawn from eight nested sets per identity. We compare fresh transforms, one shared transform, and recurring hidden pools of four and eight. Two identity assignments (seeds 91831 and 91843, called A and B), three model seeds (601, 607, 613), one key seed (92101), and one record-set seed (92107) were fixed before the follow-up was run. The accompanying artifact documents the protocol and execution settings.

\subsection{Attacker Models}
We evaluate three neural-network architectures. A \emph{single-record multilayer perceptron (MLP)} predicts an unprotected face embedding from one protected record and serves as the one-record baseline. A \emph{mean-MLP} first averages the protected records component-wise, then predicts an embedding from that average. A \emph{DeepSets} model \cite{zaheer2017deepsets} instead applies a shared encoder $\phi$ to each record, averages the encoded representations, and uses a decoder $\rho$ to predict the embedding. The latter two architectures accept multiple records without depending on their order. The single-record and mean MLPs use two linear layers ($d\rightarrow256\rightarrow512$); DeepSets uses $\phi:d\rightarrow256\rightarrow256$ and $\rho:256\rightarrow256\rightarrow512$. All outputs are $\ell_2$-normalized. The target during training is the normalized average of the source embeddings exposed for that training example. We minimize
\begin{equation}\label{eq:loss}
\mathcal{L}(z,u)=1-\cos(z,u)+0.1\,\lVert z-u\rVert_2^2/512,
\end{equation}
where $z$ is the predicted embedding and $u$ is the normalized source-embedding target. We train with Adam using a learning rate of $10^{-3}$, weight decay $10^{-4}$, up to 120 epochs, and early stopping with patience 30. The gallery image used for a test identity is never a training target.

\subsection{Protection Schemes and Implementation Checks}
The primary experiments use existing implementations of IoM-GRP (300 codes, $q=16$, one-hot $d=4{,}800$) \cite{jin2018iom} and PolyProtect (170 real outputs, window size 5, overlap 2) \cite{polyprotect2022}. Supporting experiments examine 128-bit BioHash \cite{teoh2004biohashing} and 512-bit MLP-Hash \cite{mlphash2023}. We follow the cited schemes with explicitly stated adaptations to the embedding dimension and evaluation task. For example, the original PolyProtect study used 128-dimensional embeddings, while our main protocol uses 512-dimensional ArcFace features and a learned gallery linkage rather than inversion or EER. The main PolyProtect condition uses naive random parameters instead of its stricter score-conditioned selection.

We checked the implementations against hand-calculated IoM argmax and one-hot examples, positive-scale invariance, and PolyProtect window/padding cases. A separate MOBIO/FEI audit re-extracted all 4{,}177 embeddings, with normalized outputs agreeing within $2.98\times10^{-8}$. All 48 polynomial audit cases agreed with an independent scalar calculation after float32 casting. Independently computed cosine scores differed by at most $1.33\times10^{-15}$, with no prediction mismatch or gallery/probe overlap. These implementation checks reduce the risk of coding errors, but do not constitute independent reproduction of every experimental result.

\subsection{Evaluation and Statistical Analysis}
Let $T$ be the set of held-out test cases. Each $t\in T$ has a true identity $y_t$ and predicted embedding $z_t$. The gallery contains one unprotected embedding $g_j$ for each candidate identity $j\in\{1,\ldots,G\}$ and includes the true identity for every test case. We calculate
\begin{equation}\label{eq:top1}
\mathrm{Top1}=\frac{1}{|T|}\sum_{t\in T}\mathbf{1}\!\left[\arg\max_{j}\cos(z_t,g_j)=y_t\right],
\end{equation}
where random guessing succeeds at rate $1/G$. We also compute verification area under the receiver operating characteristic (ROC) curve (AUROC) from genuine and impostor probe-gallery cosine scores. This is a pairwise verification measure, not a multiclass classification AUROC. Our primary comparison is the difference in top-1 accuracy between ten records and one record:
\begin{equation}\label{eq:gain}
\begin{aligned}
\Delta_c={}&\mathrm{Top1}^{\mathrm{mean}}_c(n{=}10)\\
&-\mathrm{Top1}^{\mathrm{single}}_c(n{=}1).
\end{aligned}
\end{equation}
Here, $c$ indexes one dataset, protection scheme, and identity assignment within the pool-4 condition; $n$ is the number of protected records, so $n=10$ and $n=1$ denote the ten-record and one-record cases. We evaluate eight prespecified pool-4 comparisons: two datasets, two schemes, and two identity assignments. Confidence intervals are obtained by crossed resampling of model seeds and identities. Identity-level sign-flip permutation tests give the $p$-values, with Holm correction across the eight primary tests. The reported 95\% intervals are pointwise, not multiplicity-adjusted. We call a fresh-key result \emph{chance-compatible} when its interval includes the gallery chance rate, as this is not evidence of equivalence to guessing or a proof of privacy.

\section{\uppercase{Results}}
\subsection{Main Finding: Additional Records with Pool-4 Reuse}
\begin{figure}[t]
\centering
\includegraphics[width=\columnwidth]{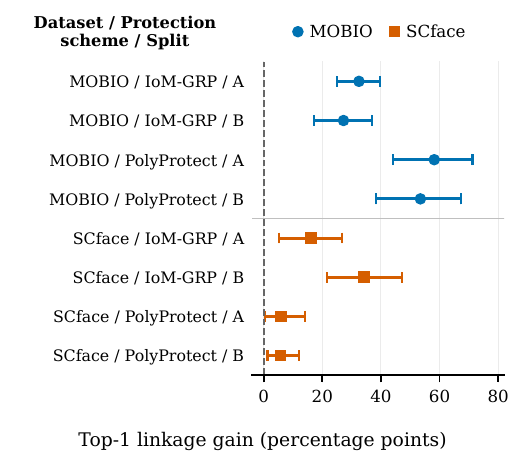}
\caption{\textbf{Pool-4 gains.} Points show the change in top-1 linkage from one to ten records. Bars show pointwise crossed-bootstrap 95\% intervals.}
\label{fig:gains}
\end{figure}

\begin{figure*}[t]
\centering
\includegraphics[width=\linewidth]{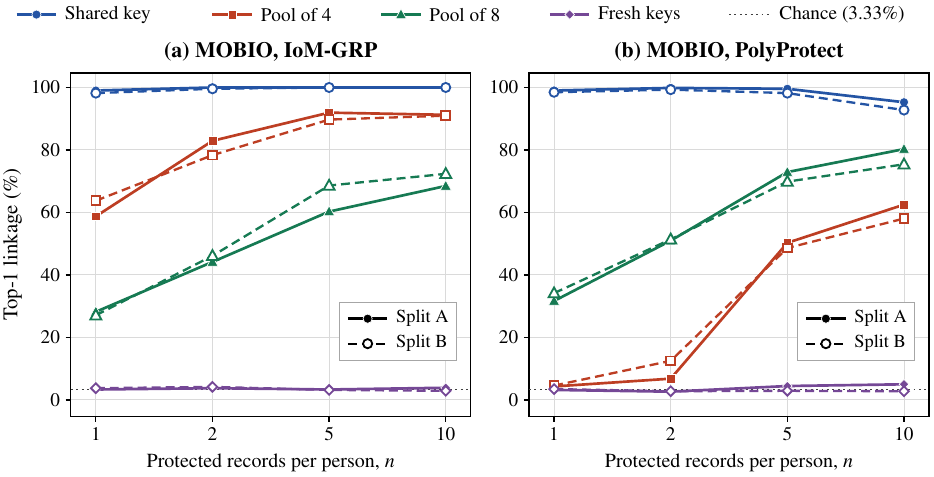}
\caption{\textbf{MOBIO linkage by record count.} Top-1 linkage is the percentage of probe sets for which the correct identity ranks first. Solid and dashed lines denote splits A and B. We use a single MLP at $n=1$ and a mean-MLP at $n=2,5,10$. At ten records in both splits, pool 4 yields higher linkage than pool 8 for IoM-GRP and lower linkage for PolyProtect.}
\label{fig:mobio-exposures}
\end{figure*}

\begin{figure*}[!t]
\centering
\includegraphics[width=\linewidth]{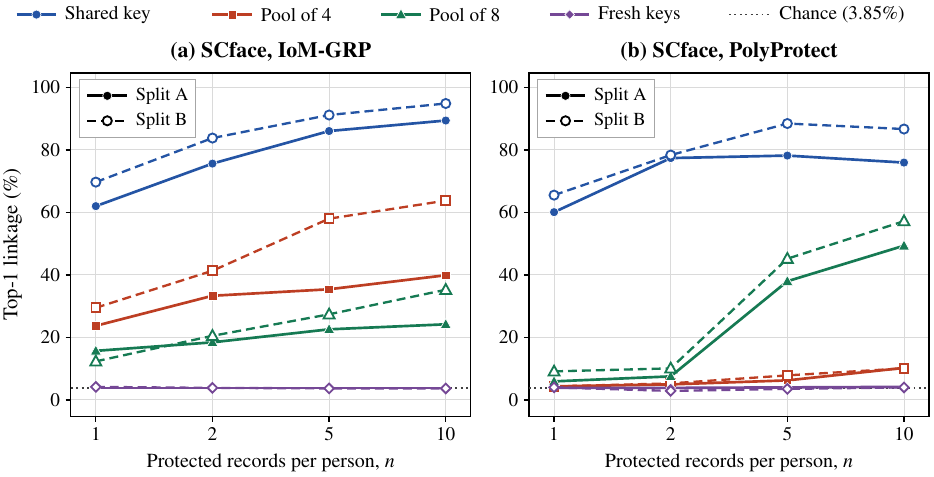}
\caption{\textbf{SCface linkage by record count.} As in Figure~\ref{fig:mobio-exposures}, the fresh-key curves overlap near chance. For ten PolyProtect records, linkage is 10.26\% and 10.10\% with pool 4 in splits A and B, respectively, compared with 49.36\% and 57.21\% with pool 8. Each split uses one draw per pool size, so the results also depend on which transforms were drawn.}
\label{fig:scface-exposures}
\end{figure*}

The clearest prespecified effect occurs when a hidden pool of four transforms is reused. All eight comparisons show higher top-1 linkage with ten records than with one. The gains range from 27.22 to 58.19 percentage points on MOBIO and from 5.77 to 34.29 points on SCface. Each comparison remains significant after correcting for eight tests (Table~\ref{tab:primary}). Thus, in the tested identity assignments and realized transform pools, additional records improved the learned attacker's closed-set top-1 linkage. This does not estimate how often the required key reuse or attacker access occurs in deployed systems. Table~\ref{tab:models} reports class-level metrics from exploratory reruns on both datasets. Figure~\ref{fig:gains} shows the primary contrasts. Figures~\ref{fig:mobio-exposures} and~\ref{fig:scface-exposures} show the performance at all four record counts and key conditions.

\begin{table*}[t]
\caption{\textbf{Primary pool-4 contrasts.} Gain is ten-record mean-MLP top-1 minus single-record MLP top-1, in percentage points (Eq.~\ref{eq:gain}). Crossed-bootstrap 95\% confidence intervals (CIs) are pointwise. Holm correction covers all eight tests. Splits A and B use seeds 91831 and 91843.}
\label{tab:primary}
\tableformat
\begin{tabular*}{\linewidth}{@{\extracolsep{\fill}}llcrrrrrr@{}}
\toprule
& & & \multicolumn{4}{c}{\thd{Pool 4, ten vs.\ one record}} & \multicolumn{2}{c@{}}{\thd{Top-1 at $n=10$ (\%)}} \\
\cmidrule(lr){4-7}\cmidrule(l){8-9}
\thd{Dataset} & \thd{Scheme} & \thd{Split} & \thd{Gain} & \thd{CI low} & \thd{CI high} & \thd{Holm} $p$ & \thd{Pool 4} & \thd{Pool 8} \\
\midrule
MOBIO & IoM-GRP & A & 32.50 & 25.00 & 39.72 & 0.004 & 91.25 & 68.47 \\
 & & B & 27.22 & 17.08 & 36.81 & 0.004 & 90.97 & 72.36 \\
\addlinespace[2pt]
 & PolyProtect & A & 58.19 & 44.17 & 71.25 & 0.004 & 62.50 & 80.28 \\
 & & B & 53.47 & 38.33 & 67.22 & 0.004 & 58.06 & 75.42 \\
\midrule
SCface & IoM-GRP & A & 16.19 & 5.29 & 26.77 & 0.006 & 39.90 & 24.20 \\
 & & B & 34.29 & 21.47 & 47.12 & 0.004 & 63.78 & 35.26 \\
\addlinespace[2pt]
 & PolyProtect & A & 5.93 & 0.48 & 14.11 & 0.034 & 10.26 & 49.36 \\
 & & B & 5.77 & 1.28 & 12.02 & 0.011 & 10.10 & 57.21 \\
\bottomrule
\end{tabular*}
\end{table*}

\begin{table*}[t]
\caption{\textbf{Exploratory pool-4 reruns.} Each row averages 12 runs equally (two schemes, two splits, three seeds). With eight probes per identity, macro recall equals accuracy. Multiclass AUROC uses one-vs-rest gallery scores. Verification AUROC uses genuine and impostor scores. Run-level 95\% intervals cluster by identity.}
\label{tab:models}
\tableformat
\begin{tabular*}{\linewidth}{@{\extracolsep{\fill}}llrrrrrr@{}}
\toprule
 & & & \multicolumn{3}{c}{\thd{Macro metrics (\%)}} & \multicolumn{2}{c@{}}{\thd{AUROC}} \\
\cmidrule(lr){4-6}\cmidrule(l){7-8}
\thd{Dataset} & \thd{Model} & $n$ & \thd{Recall} & \thd{Precision} & \thd{Specificity} & \thd{Multiclass} & \thd{Verification} \\
\midrule
MOBIO & Single MLP & 1 & 32.85 & 36.45 & 97.68 & 0.797 & 0.757 \\
 & Mean-MLP & 10 & 75.69 & 71.57 & 99.16 & 0.971 & 0.964 \\
 & DeepSets & 10 & 59.06 & 53.39 & 98.59 & 0.957 & 0.921 \\
\midrule
SCface & Single MLP & 1 & 15.46 & 18.60 & 96.62 & 0.714 & 0.664 \\
 & Mean-MLP & 10 & 31.01 & 31.48 & 97.24 & 0.884 & 0.787 \\
 & DeepSets & 10 & 36.30 & 33.70 & 97.45 & 0.921 & 0.842 \\
\bottomrule
\end{tabular*}
\end{table*}

For the separate class-metric recovery, top-1, verification AUROC, EER and selected epoch matched all 72 checked frozen model-seed runs. Class metrics are exploratory because the original class predictions and input hashes were unavailable. Therefore, the primary contrasts use the frozen outputs.

\subsection{Fresh Keys and the Difference between Pool Sizes}
Across all 56 fresh-key endpoints (two datasets, two schemes, two splits, and seven model/record-count combinations), the crossed 95\% intervals include the dataset's chance rate. We therefore did not detect reliable above-chance linkage with these trained attackers in the fresh-key setting. This is a negative result within the tested protocol, not a guarantee against stronger attackers or different ways of acquiring records.

The largest fresh-key estimate and pointwise 95\% upper limit are 5.0\% and 13.1\%, both for the ten-record Mean-MLP with PolyProtect on MOBIO (chance 3.33\%). We also calculated an exploratory simultaneous upper limit across the 56 tested endpoints using 100,000 crossed bootstrap draws per endpoint and one-sided Bonferroni-adjusted percentile limits at family level 95\%. The largest adjusted upper limit is 19.9\% (16.0 percentage points above its chance rate), for two-record DeepSets with IoM-GRP on SCface, split B. With three model seeds, this tail estimate is approximate and leaves room for material above-chance linkage.

Ten-record top-1 is lower at pool 8 than pool 4 in all four IoM-GRP cells and higher in all four PolyProtect cells. For example, on SCface split A, top-1 linkage falls from 39.90\% to 24.20\% for IoM-GRP and rises from 10.26\% to 49.36\% for PolyProtect (Figure~\ref{fig:scface-exposures}). Each size uses one realized pool per split, so the comparison combines pool size and the effect of the specific transforms drawn.

\begin{table*}[t]
\caption{\textbf{DeepSets with the adapted FaceLinkGen objective.} The difference is adapted minus original top-1 in percentage points. Rows cover all eight ten-record settings and the only endpoint whose paired 95\% CI excludes zero. The intervals are pointwise. The artifact includes all 56 endpoints.}
\label{tab:facelinkgen-adapted}
\tableformat
\begin{tabular*}{\linewidth}{@{\extracolsep{\fill}}llcrrrrrr@{}}
\toprule
& & & & \multicolumn{2}{c}{\thd{Top-1 linkage (\%)}} & \multicolumn{3}{c@{}}{\thd{Paired difference (pp)}} \\
\cmidrule(lr){5-6}\cmidrule(l){7-9}
\thd{Dataset} & \thd{Scheme} & \thd{Split} & $n$ & \thd{Original} & \thd{Adapted} & \thd{Estimate} & \thd{CI low} & \thd{CI high} \\
\midrule
MOBIO & IoM-GRP & A & 10 & 73.19 & 69.31 & $-3.89$ & $-9.44$ & 0.83 \\
 & & B & 10 & 64.58 & 63.33 & $-1.25$ & $-6.67$ & 4.03 \\
\addlinespace[2pt]
 & PolyProtect & A & 10 & 51.39 & 51.11 & $-0.28$ & $-4.58$ & 4.44 \\
 & & B & 10 & 47.08 & 47.64 & 0.56 & $-2.64$ & 4.31 \\
\midrule
SCface & IoM-GRP & A & 10 & 30.93 & 28.85 & $-2.08$ & $-14.26$ & 7.53 \\
 & & B & 5 & 47.60 & 51.28 & 3.69 & 0.80 & 7.37 \\
 & & B & 10 & 54.01 & 58.81 & 4.81 & $-0.48$ & 12.98 \\
\addlinespace[2pt]
 & PolyProtect & A & 10 & 28.21 & 27.24 & $-0.96$ & $-3.21$ & 0.96 \\
 & & B & 10 & 32.05 & 33.01 & 0.96 & $-0.96$ & 3.69 \\
\bottomrule
\end{tabular*}
\end{table*}

In a separate MOBIO/FEI pool-4 study, three new pool seeds per dataset and split varied both transforms and slot assignments. Ten-minus-one-record mean-MLP gains were positive in all 12 IoM-GRP cells and 9 of 12 PolyProtect cells. These are exploratory, overlapping samples, not independent population replications. A separate MOBIO BioHash sweep also varied with partition: ten-record top-1 at pool 7 was 34.44\%, 30.42\%, and 8.89\% across three assignments. These results do not identify a pool size above which linkage stays at chance across all tested settings.

\subsection{Exploratory Adapted FaceLinkGen Comparison}\label{sec:facelinkgen-adaptation}
We adapted FaceLinkGen's single-input PPFR cosine-distillation objective to protected vectors and compared it with a rerun of our attacker on identical MOBIO and SCface pool-4 sets. Both methods used identical IoM-GRP and PolyProtect outputs, record counts (1, 2, 5, 10), unprotected galleries with one template per identity, splits, training identities, set draws, architectures and three model seeds. Single-MLP was used for one record; Mean-MLP and DeepSets were compared separately for 2, 5, and 10 records. Our attacker adds a 0.1-weighted mean squared error (MSE) term to cosine loss and the adapted method uses cosine loss alone. Table~\ref{tab:facelinkgen-adapted} summarizes selected settings. The artifact reports all 56 endpoints with pointwise 95\% crossed-bootstrap intervals for both methods. For paired differences, we resample the same model seeds and test identities for each method. These exploratory intervals are not adjusted for multiple comparisons.

Our first implementation computed the two loss terms in separate forward passes. The results differed from 33 of the 56 frozen pool-4 endpoint means. The largest shortfall was 6.09~percentage points (SCface IoM-GRP, split B, ten records, DeepSets). Using the same GPU, inputs and random seeds, we recovered all three frozen seed-level top-1 scores by computing both loss terms within one forward pass. We therefore reran both arms using the original trainer and recomputed paired intervals. The corrected SCface difference is +4.81 points (paired 95\% CI [$-0.48$, 12.98]). Our method matched 56 of 56 frozen means. Only the five-record endpoint in that cell excludes zero (+3.69 points, paired 95\% CI [0.80, 7.37]). The intervals are pointwise across 56 exploratory endpoints and do not establish a general objective advantage.

We train the adapted model from scratch in the local ArcFace embedding space. Its target is the normalized mean of the source embeddings for the protected set. It omits the image-domain and cross-image De-ID losses and uses a small unprotected gallery. However, these comparisons are exploratory, as the primary contrasts use the frozen outputs.

\subsection{Control Checks}
We tested whether the gains depended on grouping distinct records from the same person. We also checked whether revealing the hidden pool slots changed linkage performance. Giving the DeepSets model the actual pool-slot labels changed MOBIO BioHash top-1 by only $-0.83$ to $+4.44$ points for pools of three, four, five, and seven. Replacing nine of ten target records with records from other people reduced linkage to the MOBIO chance rate (3.33\%) for pool sizes three and four and for fresh keys. In the fresh-key condition, repeating one image ten times and using ten distinct images both gave 3.33\%. An unprotected averaged-embedding oracle, by contrast, achieved 100\% top-1. Together, these checks support the interpretation that the observed increase requires useful same-person protected records, not just more input vectors.

PolyProtect also showed residual linkage without any learned attacker. Its native cross-record matching reached 10.9--14.5\% on MOBIO and 7.2--14.3\% on SCface across three native key seeds. All twelve tests were above a gallery-label permutation null after Holm correction ($p=0.006$). This is consistent with the original report of linkage under naive PolyProtect parameters \cite{polyprotect2022}, but native matching and learned gallery linkage measure distinct attack scenarios.

\section{\uppercase{Discussion}}
When a system repeatedly draws from a small pool of hidden transforms, additional records from one person can improve linkage for an attacker trained on examples from that pool. The effect varies by scheme and dataset, and individual pool draws matter. Linkage need not increase with each additional record or decrease with each increase in pool size.

All tested learned attacks under fresh keys were chance-compatible, but this does not establish privacy. Fresh transforms may also complicate legitimate matching unless the verifier can securely manage and apply the appropriate transforms. A separately documented, unpublished companion report, \emph{Source-Level Key-Provenance Analysis: Source Analysis and Trusted Verification} (2026), explores a trusted-key verifier \cite{sourceSecurityUtility2026}. Both primary utility comparisons fail the prespecified three-percentage-point non-inferiority gate. This does not prove worse performance; it means that a loss greater than the margin has not been ruled out. Consequently, fresh keys cannot yet be recommended as an operationally validated remedy.

\subsection{Using Key Scope as an Implementation Audit}
A practical response is to check how the system actually assigns transforms, rather than relying on labels such as ``fresh-key'' in a configuration. Let $s$ denote a protection operation, $\kappa_s(r)$ its transform or key label for record $r$, and $Q_q=\{r_1,\ldots,r_q\}$ a set of $q$ different records. If static analysis proves that the operation can select no more than $K_s$ distinct values, the number of repeated assignments obeys
\begin{equation}\label{eq:reuse-bound}
\begin{aligned}
D_s(q) &= q-\bigl|\{\kappa_s(r):r\in Q_q\}\bigr| \\
       &\geq \max(0,\,q-K_s).
\end{aligned}
\end{equation}
Equation~\eqref{eq:reuse-bound} counts guaranteed repeats. With one fixed transform, every assignment after the first is a repeat. Reuse may also occur when $q\leq K_s$. The bound can flag possible reuse without biometric images. However, linkage and legitimate matching performance require empirical evaluation under the relevant access conditions.

\subsection{Access and Capture Sensitivity}\label{sec:sensitivity}
We compared ten-record Mean-MLP linkage with a training-free reference using the same test sets and gallery identities. The reference averages each probe's cosine scores to the \emph{protected} gallery, whereas the learned setting uses an unprotected gallery. Under pool 4, protected-gallery top-1 ranged from 36.06\% to 95.42\% across the eight cells. It exceeded the frozen Mean-MLP in six cells. This comparison quantifies the relevance of the gallery-access assumption.

We also reran ten-record Mean-MLP on SCface using one seeded subset of 39 of 78 paired training identities per split, with the same pool, validation and test sets, and three model seeds. Half-minus-full top-1 differences ranged from $-30.93$ to 1.12 percentage points across the four scheme/split cells. This sensitivity check samples one reduced training set per split.

For capture context, we matched SCface visible and infrared probes from the same subject, physical camera, and distance (151 and 155 valid pairs in the two test splits). For single unprotected ArcFace probes against the mugshot gallery, identity-balanced top-1 fell from 88.46\% to 75.38\% in split A and from 95.51\% to 80.13\% in split B. Infrared-minus-visible differences were $-13.08$ and $-15.38$ percentage points (paired identity-bootstrap 95\% intervals $[-20.51,-6.15]$ and $[-20.51,-10.26]$). This check characterizes the embedding baseline under these capture conditions.

\subsection{Limitations}
Our attacker assumes paired training data from the target pool, known grouping of records, and a small gallery containing the correct identity. Split assignments share identities. Pool 8 uses one draw per assignment. The FaceLinkGen-objective comparison is an adaptation with a different loss, and does not implement image-domain or De-ID cross-image supervision. The fresh-key bounds apply to the tested endpoints and do not establish equivalence to chance. Results are conditional on the tested architectures, ArcFace representation, gallery and schemes. The spectrum check measures unprotected recognition.

We did not isolate the effects of pose and occlusion or measure linkage separately for visible and infrared protected records. Performance in larger galleries and the prevalence of transform reuse in deployed systems remain open questions.

\subsection{Data and Code Availability}
To support reproducibility, the accompanying research artifact contains source, configurations, focused tests, aggregate results, scripts, and seeds for checking the reported results. It excludes biometric data and identity-level outputs. Access to MOBIO and SCface data requires authorization from their respective custodians \cite{mobioPortal,scfacePortal}; FEI and LFW are also subject to their own terms.

The accompanying reproducibility materials preserve hash-verified snapshots of six historical source files implicated by provenance checks. These snapshots are distinct from the current pipeline; the frozen primary results are unchanged.

\noindent\textbf{Artifact availability:}
\url{https://doi.org/10.5281/zenodo.24892641}.

\section{\uppercase{Conclusion}}
Repeated use of hidden protection transforms can increase the amount of information that multiple protected face records reveal to a learned attacker. In our fixed MOBIO/SCface evaluation, all eight prespecified pool-of-four comparisons showed positive increases in linkage performance from one to ten exposures, and these increases remained significant after correction for multiple testing. In contrast, all fresh-key endpoints remained consistent with chance-level performance under the tested conditions. Additional experiments with independently generated transform pools and BioHash further indicate that the impact of repeated exposures depends on the protection scheme and dataset, suggesting that larger transform pools do not necessarily provide stronger protection. These findings highlight the importance of auditing the actual scope of transform reuse in face template protection systems. However, they do not establish a universal privacy guarantee, quantify the likelihood of successful attacks in real-world deployments, or demonstrate that fresh-key configurations preserve recognition utility. 

Future work will investigate independently regenerated transform pools across a broader range of datasets and protection schemes, evaluate attackers without same-pool paired training and under larger or open-set gallery conditions, and implement secure fresh-key verification to assess the resulting trade-off between privacy and recognition performance under realistic operating conditions.

\addvspace{19pt plus 8pt minus 3pt}
\noindent\begin{minipage}[b]{\columnwidth}
\setlength{\parindent}{0.5cm}
\section*{\uppercase{Acknowledgements}}
\setlength{\parskip}{0.5\baselineskip}
Manish and Luigi extend their heartfelt gratitude to their families for their unwavering love, encouragement, and support throughout their academic journey. Their sacrifices and belief in their aspirations made this achievement possible.

They are also sincerely grateful to Dr. Sani Abdullahi for his invaluable supervision, guidance, and constructive feedback throughout this research. His encouragement, patience, and mentorship have greatly strengthened this work and contributed to their growth.

Portions of the research in this paper use the SCface database of facial images. Credit is hereby given to the University of Zagreb, Faculty of Electrical Engineering and Computing for providing the database.
\end{minipage}

\bibliographystyle{apalike}
{\small
\let\originalthebibliography\thebibliography
\renewcommand{\thebibliography}[1]{%
  \setlength{\bibhang}{16pt}%
  \originalthebibliography{#1}%
  \setlength{\itemsep}{5pt plus 1.5pt minus .35pt}%
  \interlinepenalty=10000\relax}
\bibliography{references}}

@article{li2014multiplicity,
  author  = {Li, Cai and Hu, Jiankun},
  title   = {Attacks via Record Multiplicity on Cancelable Biometrics Templates},
  journal = {Concurrency and Computation: Practice and Experience},
  volume  = {26},
  number  = {8},
  pages   = {1593--1605},
  year    = {2014},
  doi     = {10.1002/cpe.3042}
}

@article{polyprotect2022,
  author  = {Krivoku{\'c}a Hahn, Vedrana and Marcel, S{\'e}bastien},
  title   = {Towards Protecting Face Embeddings in Mobile Face Verification Scenarios},
  journal = {IEEE Transactions on Biometrics, Behavior, and Identity Science},
  year    = {2022},
  doi     = {10.1109/TBIOM.2022.3140472}
}

@article{benchmark2025,
  author  = {Otroshi Shahreza, Hatef and Melzi, Pietro and Osorio-Roig, Dail{\'e} and Rathgeb, Christian and Busch, Christoph and Marcel, S{\'e}bastien and Tolosana, Ruben and Vera-Rodriguez, Ruben},
  title   = {Benchmarking of Cancelable Biometrics for Deep Templates},
  journal = {EURASIP Journal on Image and Video Processing},
  volume  = {2026},
  year    = {2026},
  doi     = {10.1186/s13640-025-00679-y}
}

@article{maximal2024,
  author  = {Otroshi Shahreza, Hatef and Shkel, Yanina Y. and Marcel, S{\'e}bastien},
  title   = {On Measuring Linkability of Multiple Protected Biometric Templates Using Maximal Leakage},
  journal = {IEEE Access},
  volume  = {12},
  pages   = {106618--106630},
  year    = {2024},
  doi     = {10.1109/ACCESS.2024.3433536}
}

@article{jin2018iom,
  author  = {Jin, Z. and Hwang, J. Y. and Lai, Y. L. and Kim, S. and Teoh, A. B. J.},
  title   = {Ranking-Based Locality Sensitive Hashing-Enabled Cancelable Biometrics: Index-of-Max Hashing},
  journal = {IEEE Transactions on Information Forensics and Security},
  year    = {2018},
  doi     = {10.1109/TIFS.2017.2753172}
}

@misc{facelinkgen2026,
  author       = {Guo, Wenqi and Qian, Qingyun and Shehata, Mohamed S. and Du, Shan},
  title        = {{FaceLinkGen}: A Re-evaluation of Identity Leakage in Privacy-Preserving Face Recognition and Face Anonymization Systems Using Simple Distillation},
  year         = {2026},
  howpublished = {arXiv:2602.02914, version 4},
  url          = {https://arxiv.org/abs/2602.02914v4},
  note         = {Version 4, revised 29 September 2026}
}

@inproceedings{han2026,
  author       = {Han, Dong and Li, Yong and Denzler, Joachim},
  title        = {Realistic Face Reconstruction from Facial Embeddings via Diffusion Models},
  booktitle    = {Proceedings of the AAAI Conference on Artificial Intelligence},
  volume       = {40},
  pages        = {4538--4546},
  year         = {2026},
  doi          = {10.1609/aaai.v40i6.42453},
  url          = {https://ojs.aaai.org/index.php/AAAI/article/view/42453}
}

@techreport{sourceSecurityUtility2026,
  author       = {{Anonymous}},
  title        = {Source-Level Key-Provenance Analysis: Source Analysis and Trusted Verification},
  institution  = {Unpublished companion technical report},
  year         = {2026},
  note         = {Not peer reviewed; repository report dated 2026-09-25}
}

@inproceedings{zaheer2017deepsets,
  author    = {Zaheer, Manzil and others},
  title     = {Deep Sets},
  booktitle = {Advances in Neural Information Processing Systems},
  volume    = {30},
  year      = {2017},
  url       = {https://papers.nips.cc/paper/2017/hash/f22e4747da1aa27e363d86d40ff442fe-Abstract.html}
}

@inproceedings{deng2019arcface,
  author    = {Deng, Jiankang and Guo, Jia and Xue, Niannan and Zafeiriou, Stefanos},
  title     = {{ArcFace}: Additive Angular Margin Loss for Deep Face Recognition},
  booktitle = {Proceedings of the IEEE/CVF Conference on Computer Vision and Pattern Recognition},
  pages     = {4690--4699},
  year      = {2019},
  doi       = {10.1109/CVPR.2019.00482}
}

@article{mobio,
  author       = {Khoury, Elie and El-Shafey, Laurent and McCool, Christopher and G{\"u}nther, Manuel and Marcel, S{\'e}bastien},
  title        = {Bi-modal Biometric Authentication on Mobile Phones in Challenging Conditions},
  journal      = {Image and Vision Computing},
  volume       = {32},
  number       = {12},
  pages        = {1147--1160},
  year         = {2014},
  doi          = {10.1016/j.imavis.2013.10.001}
}

@misc{mobioPortal,
  author       = {{Idiap Research Institute}},
  title        = {{MOBIO} Face Database},
  year         = {2026},
  howpublished = {Idiap Research Institute, \url{https://www.idiap.ch/en/scientific-research/data/mobio}},
  note         = {Accessed: 2026-10-01; access is subject to the dataset provider's conditions}
}

@article{scface,
  author  = {Grgic, Mislav and Delac, Kresimir and Grgic, Sonja},
  title   = {{SCface}---Surveillance Cameras Face Database},
  journal = {Multimedia Tools and Applications},
  volume  = {51},
  number  = {3},
  pages   = {863--879},
  year    = {2011},
  doi     = {10.1007/s11042-009-0417-2}
}

@misc{scfacePortal,
  author       = {{SCface Project}},
  title        = {{SCface} Surveillance Cameras Face Database},
  year         = {2026},
  howpublished = {Dataset documentation, \url{https://www.scface.org/}},
  note         = {Accessed: 2026-10-01; research access and redistribution conditions apply}
}

@article{ratha2001enhancing,
  author  = {Ratha, Nalini K. and Connell, Jonathan H. and Bolle, Ruud M.},
  title   = {Enhancing Security and Privacy in Biometrics-Based Authentication Systems},
  journal = {IBM Systems Journal},
  volume  = {40},
  number  = {3},
  pages   = {614--634},
  year    = {2001},
  doi     = {10.1147/sj.403.0614}
}

@article{patel2015cancelable,
  author  = {Patel, Vishal M. and Ratha, Nalini K. and Chellappa, Rama},
  title   = {Cancelable Biometrics: A Review},
  journal = {IEEE Signal Processing Magazine},
  volume  = {32},
  number  = {5},
  pages   = {54--65},
  year    = {2015},
  doi     = {10.1109/MSP.2015.2434151}
}

@misc{iso24745,
  author       = {{ISO/IEC}},
  title        = {{ISO/IEC} 24745:2022 Information Security, Cybersecurity and Privacy Protection---Biometric Information Protection},
  howpublished = {International Organization for Standardization},
  year         = {2022}
}

@article{abdullahi2024survey,
  author  = {Abdullahi, Sani M. and Sun, Shuifa and Wang, Beng and Wei, Ning and Wang, Hongxia},
  title   = {Biometric Template Attacks and Recent Protection Mechanisms: A Survey},
  journal = {Information Fusion},
  volume  = {103},
  pages   = {102144},
  year    = {2024},
  doi     = {10.1016/j.inffus.2023.102144}
}

@article{teoh2004biohashing,
  author  = {Teoh, Andrew Beng Jin and Ngo, David Chek Ling and Goh, Alwyn},
  title   = {{BioHashing}: Two Factor Authentication Featuring Fingerprint Data and Tokenised Random Number},
  journal = {Pattern Recognition},
  volume  = {37},
  number  = {11},
  pages   = {2245--2255},
  year    = {2004},
  doi     = {10.1016/j.patcog.2004.04.011}
}

@inproceedings{mlphash2023,
  author    = {Otroshi Shahreza, Hatef and Krivoku{\'c}a Hahn, Vedrana and Marcel, S{\'e}bastien},
  title     = {{MLP-Hash}: Protecting Face Templates via Hashing of Randomized Multi-Layer Perceptron},
  booktitle = {Proceedings of the 31st European Signal Processing Conference (EUSIPCO)},
  pages     = {605--609},
  year      = {2023},
  doi       = {10.23919/EUSIPCO58844.2023.10289780}
}

@article{gomezbarrero2018unlinkability,
  author  = {Gomez-Barrero, Marta and Galbally, Javier and Rathgeb, Christian and Busch, Christoph},
  title   = {General Framework to Evaluate Unlinkability in Biometric Template Protection Systems},
  journal = {IEEE Transactions on Information Forensics and Security},
  volume  = {13},
  number  = {6},
  pages   = {1406--1420},
  year    = {2018},
  doi     = {10.1109/TIFS.2017.2788000}
}

@inproceedings{otroshi2024breaking,
  author    = {Otroshi Shahreza, Hatef and Marcel, S{\'e}bastien},
  title     = {Breaking Template Protection: Reconstruction of Face Images from Protected Facial Templates},
  booktitle = {Proceedings of the 18th IEEE International Conference on Automatic Face and Gesture Recognition (FG)},
  pages     = {1--7},
  year      = {2024},
  doi       = {10.1109/FG59268.2024.10581959}
}

@article{fei2010,
  author  = {Thomaz, Carlos Eduardo and Giraldi, Gilson Antonio},
  title   = {A New Ranking Method for Principal Components Analysis and Its Application to Face Image Analysis},
  journal = {Image and Vision Computing},
  volume  = {28},
  number  = {6},
  pages   = {902--913},
  year    = {2010},
  doi     = {10.1016/j.imavis.2009.11.005}
}

@techreport{lfw2007,
  author      = {Huang, Gary B. and Ramesh, Manu and Berg, Tamara and Learned-Miller, Erik},
  title       = {Labeled Faces in the Wild: A Database for Studying Face Recognition in Unconstrained Environments},
  institution = {University of Massachusetts, Amherst},
  number      = {07-49},
  year        = {2007}
}

@misc{scfaceRelease,
  author = {{University of Zagreb, Faculty of Electrical Engineering and Computing}},
  title = {{SCface Database Release Agreement}},
  year = {n.d.},
  howpublished = {\href{https://www.scface.org/SCface_release_agreement.pdf}{SCface website}},
  note = {Accessed 6 December 2026}
}

@misc{mobioConditions,
  author = {{Idiap Research Institute}},
  title = {{Bob Face Recognition Benchmarks: MOBIO Database}},
  year = {n.d.},
  howpublished = {\href{https://www.idiap.ch/software/bob/docs/bob/bob.bio.face_ongoing/master/databases/databases_for_benchmark.html}{Idiap documentation}},
  note = {Accessed 6 December 2026}
}

\end{document}